\documentclass[journal,twoside,web]{ieeecolor}
\usepackage{generic}
\usepackage{caption}
\usepackage{amsmath,amssymb,amsfonts}
\usepackage{graphicx}
\usepackage{textcomp}
\usepackage{epstopdf}
\usepackage{multirow}
\usepackage{booktabs}
\usepackage{algorithm,algpseudocode}
\usepackage{array}
\usepackage[caption=false,font=normalsize,labelfont=sf,textfont=sf]{subfig}
\usepackage{stfloats}
\usepackage{url}
\usepackage[colorlinks=true, citecolor=blue, linkcolor=blue]{hyperref}
\def\BibTeX{{\rm B\kern-.05em{\sc i\kern-.025em b}\kern-.08em
    T\kern-.1667em\lower.7ex\hbox{E}\kern-.125emX}}
\begin{document}
\title{MMPS-TTA: Test-Time Adaptation for Multimodal Polyp Segmentation}
\author{Zhengyi Liu, Junnan Zhou, Zhiqiu Yu, Xianyong Fang, Zhengzheng Tu, Linbo Wang
\thanks{This work is supported by National Natural Science Foundation of China under Grant 62376005 (Corresponding author: Linbo Wang).}
\thanks{Zhengyi Liu, Junnan Zhou, Zhiqiu Yu, Xianyong Fang, Zhengzheng Tu, and Linbo Wang are with School of Computer Science and Technology, Anhui University, Hefei, China(e-mail: liuzywen@ahu.edu.cn, z253641@163.com, q35502135q@126.com, fangxianyong@ahu.edu.cn, zhengzhengahu@163.com, wanglb@ahu.edu.cn)}
}

\maketitle

\begin{abstract}

Multimodal polyp segmentation models that integrate visual features with the structured lesion attributes often suffer from performance degradation under domain shifts and missing texts, which commonly occur in real-world clinical scenarios. To address these challenges, we propose a novel test-time adaptation framework for multimodal polyp segmentation, named MMPS-TTA, which jointly handles visual domain shifts and textual modality absence during inference.
Central to MMPS-TTA is the domain catalyst strategy, which identifies and selectively modulates distribution-shift-sensitive points in shallow-layer features, allowing the adaptation effects to progressively propagate to deeper layers and reduce discrepancies between target-domain representations and source-domain statistics.
To address missing textual information, MMPS-TTA further introduces a semantic agent reconstruction strategy, which recovers the structured lesion attributes from an attribute vault through the cross-modal interaction learned by the source multimodal model, enabling robust segmentation when textual guidance is unavailable. Extensive experiments on multimodal polyp segmentation benchmarks demonstrate that MMPS-TTA achieves superior performance under domain-shift and modality-missing scenarios. Additional generalization experiments further validate the effectiveness of the proposed framework across diverse adaptation settings.
\href{https://github.com/liuzywen/MMPS-TTA}{$^{1}$}
\end{abstract}


\section{Introduction}
Polyp segmentation \cite{9314114,10582399,11153032} plays a crucial role in medical image analysis by enabling precise detection and delineation of colorectal polyps.
Existing studies \cite{tomar2022tganet,zhang2024madapter,zhao2025text,dhakal2024vlsm,huang2025cross} have demonstrated that multimodal segmentation models leveraging the structured lesion-attribute texts as complementary information achieve better performance than unimodal ones.
Moreover, medical research centers are capable of collecting large-scale paired image-text datasets due to their comprehensive data acquisition systems. These datasets not only contain abundant endoscopic images but also well-annotated lesion attributes such as count, size, color, shape, and location, providing rich semantic guidance for model training.

\begin{figure}
	\centering
\begin{tabular}{c}
\includegraphics[width=1\linewidth]{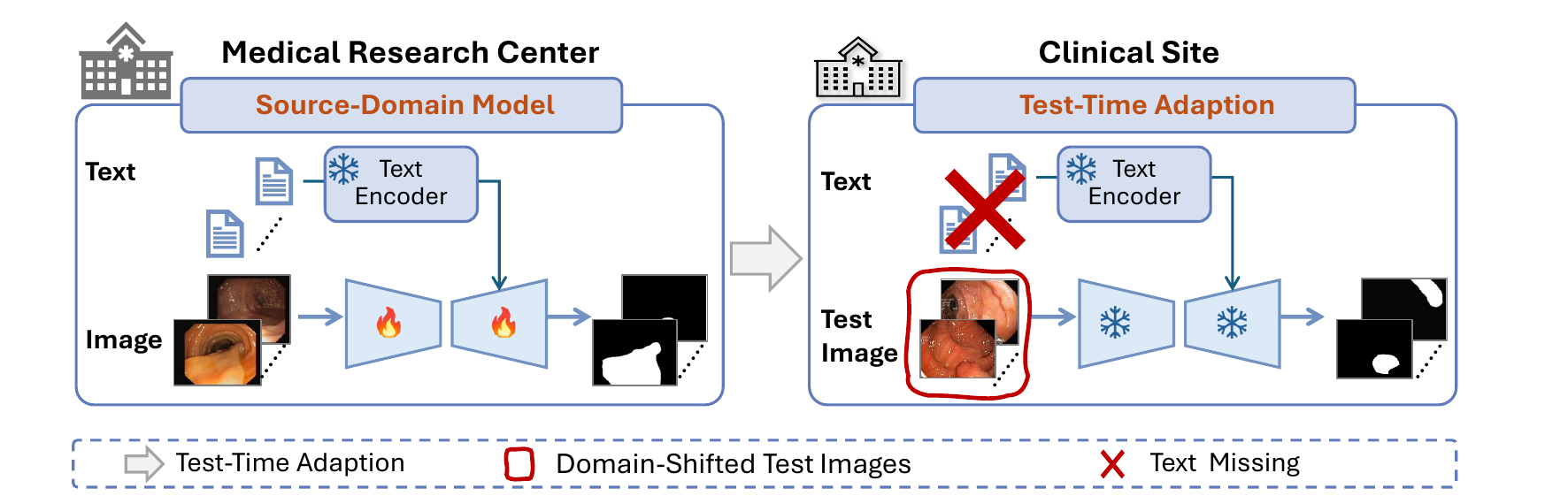}\\
\small(a) Application scenario of the proposed new task.\\
\includegraphics[width=1\linewidth]{Images/DistributionRadar.pdf}\\
\small(b) Domain catalyst distribution. (c) Attribute compatibility. \\
\end{tabular}
\caption{Application scenario and two novelty: domain catalyst and semantic agent reconstruction.
(a) Applying a pretrained multimodal model from a medical research center to a clinical site often faces  domain shift and text missing, potentially leading to performance degradation and restricting practical use.
(b) The distribution of the test images (blue) is brought closer to that of the source-domain model (green), forming a tall and narrow distribution (orange).
(c) The similarity of the reconstructed text to the average attributes of each category in the attribute vault (green) is close to that of the original text (blue). \label{fig:Motivation}}
\end{figure}

However, the  multimodal model pretrained at medical research
centers may face two important challenges in the real-world deployment application at clinical sites, as shown in Fig. \ref{fig:Motivation} (a).
First, due to the differences in imaging devices, protocols, patient demographics, and preprocessing methods, domain shift is the most important issue. Second, the pretrained model relies on text as auxiliary input, but the structured lesion-attribute texts are often partially or entirely unavailable, limiting its applicability, as such texts in some clinical sites are generated much later than the segmentation process \cite{ye2025alleviating}.
The two factors can cause a notable drop in performance and render the model unusable.
Therefore, we propose a test-time adaptation (TTA) task for multimodal polyp segmentation to effectively bridge domain and modality gaps.

To address the domain shift challenge, traditional domain adaptation methods typically require pre-collected unlabeled target-domain data to reduce distribution discrepancies, while domain generalization methods aim to learn domain-robust representations without explicitly adapting to newly encountered target distributions. However, in real clinical deployment, target-domain data may not be available beforehand, and unpredictable distribution shifts can limit the generalization of pretrained models. In contrast, TTA enables online adaptation to unseen distribution shifts using only the pretrained source model and sequentially arriving unlabeled test samples, making it well suited for clinical deployment. {\textcolor{black}{Among the TTA methods, the model adaptation methods~\cite{wang2021tent,niu2023SAR} modify the model parameters or latent features to better fit the target domain,
while data adaptation methods~\cite{gan2023decorate,yang2024exploring} push the test images toward the source domain so that they better align with the source-domain model.
Unlike existing data adaptation methods, we propose a Domain Catalyst strategy that selectively modulates distribution-shift-sensitive spatial locations in shallow-layer features, allowing the adaptation effects to propagate to deeper layers and bring target-domain representations closer to source-domain statistics, thereby improving their compatibility with the frozen source model.}}
From Fig. \ref{fig:Motivation} (b), the adjusted feature distribution (orange) is closer to the source-domain model distribution (green) compared to the original feature distribution (blue). Moreover, the low-mean and long-tail characteristics of the original distribution are both significantly  mitigated.

{\textcolor{black}{To address missing textual information, several non-TTA methods have explored text-free inference. AdaMM~\cite{zhu2026no} employs knowledge distillation and cross-modal feature transfer, while SGSeg~\cite{ye2024enabling} reconstructs lesion-related information using object detection and text supervision. ProLearn~\cite{ye2025alleviating} retrieves semantic guidance from learned prototypes. However, these methods rely on source-domain training or supervision, limiting their direct applicability to TTA settings.
To provide semantic guidance for polyp lesion
attributes while addressing the challenge that source-domain
data is unavailable during test-time adaptation, we propose
a semantic agent reconstruction strategy.}} A semantic agent representing the structured lesion attributes of the test image is reconstructed from an attribute vault through the cross-modal interaction relationship learned by the frozen source multimodal model.
From Fig. \ref{fig:Motivation} (c), the reconstructed attributes remain semantically compatibility with the corresponding ground-truth lesion attributes.

Our contributions can be summarized as follows:
\begin{itemize}
\item We propose a test-time adaptation framework for multimodal polyp segmentation that integrates image features with the structured lesion-attribute texts, bridging both domain and modality gaps.
\item To address domain shift, we propose a domain catalyst strategy that identifies and selectively modulates distribution-shift-sensitive catalyst points in shallow-layer features, allowing the adaptation effects to progressively propagate to deeper layers and reduce the discrepancy between target representations and source-domain statistics.
\item To address text missing issue, we propose semantic agent reconstruction strategy, which reconstructs the structured lesion-attribute text embeddings from an attribute vault through the cross-modal interaction learned by the source multimodal model, allowing the source-domain model to operate reliably even in the absence of textual input.
\end{itemize}

\section{Related Works}
\subsection{Multimodal Polyp Segmentation}
Polyp segmentation is a fundamental task in medical image analysis, aimed at accurately delineating polyps in colonoscopy images. It is crucial for early detection and diagnosis of colorectal diseases.
PraNet \cite{fan2020pranet} employs a parallel reverse attention strategy to refine boundary details and capture both global and local context.
SAM-Adapter \cite{chen2023sam} and its variants \cite{chen2025sam2,chen2025sam3} attain strong performance by integrating the segment anything model (SAM) \cite{kirillov2023segment} with adapter-based fine-tuning.
For multimodal polyp segmentation, TGANet \cite{tomar2022tganet} is the first work to introduce text-guided polyp segmentation via attention strategy. The following works \cite{zhang2024madapter,zhao2025text,dhakal2024vlsm,11002644} further enhance the text fusion performance. MIT-SAM \cite{10966035} introduces the SAM-enhanced image encoder and a Bert-based text encoder to extract heterogeneous features.
Although the aforementioned methods have achieved promising performance, issues such as test-time adaptation and text missing remain largely unexplored. Our work introduces TTA for multimodal polyp segmentation.

\subsection{Test-Time Adaptation}
Domain adaptation (DA)~\cite{zhao2023towards,zhao2024stable} and domain generalization (DG)~\cite{zhao2025fishertune,zhao2026open} are two common strategies for addressing distribution shifts in medical image segmentation. DA assumes that target-domain data are available during training and aims to minimize the discrepancy between source and target distributions.
In contrast, DG uses only source-domain data during training and aims to learn representations that generalize directly to unseen domains without any target-domain optimization.
However, in real clinical deployment, target-domain data may not be available beforehand, and unpredictable distribution shifts can limit the generalization of pretrained models.
TTA provides an alternative paradigm by adapting a pretrained source-domain model using only unlabeled target samples during inference, without accessing source-domain data.
Nevertheless, certain TTA methods~\cite{liu2021ttt,song2023ecotta} still require additional source-domain training before deployment, limiting their direct applicability.
In contrast, MMPS-TTA performs online adaptation directly on a pretrained source model without requiring any additional source-domain training.

{\color{black}{Model adaptation TTA methods update model parameters or introduce lightweight trainable components to accommodate target-domain shifts. Normalization-based methods~\cite{nguyen2023tipi,chen2025gradient,wang2025dr} adapt normalization parameters, while full or partial model adaptation methods~\cite{wang2022continual,niu2025SPA,wu2025a3} leverage pseudo-labels and consistency optimization. Adapter- and prompt-based methods~\cite{gao2022visual,lee2024becotta,li2026beyond} adapt lightweight modules while freezing the source model. Other approaches explore feature-level adjustment~\cite{chen2025test} and prototype-based alignment~\cite{11164921} to improve test-time generalization.
Data adaptation TTA methods~\cite{chen2024each,liu2025efficient,dong2025certaintta,wu2026sictta} adapt incoming target images to better fit the frozen source-domain model, reducing the risk of error accumulation and catastrophic forgetting associated with model parameter updates.
In contrast, we employ a Domain Catalyst strategy that selectively modulates distribution-shift-sensitive points in shallow-layer features, allowing the adaptation effects to progressively propagate to deeper layers and thereby facilitate effective domain adaptation.}}

\subsection{Multimodal TTA}
{\color{black}{Existing multimodal TTA methods address domain shifts across multiple modalities. MM-TTA~\cite{shin2022mm} combines intra-modal pseudo-label generation with inter-modal refinement for 2D-3D semantic segmentation. READ~\cite{yang2024test} mitigates noisy modality interference through adaptive cross-modal attention and confidence-aware optimization. Subsequent studies further explore attention bootstrapping~\cite{zhao2025attention}, mutual information sharing~\cite{guosmoothing}, and reliability-aware alignment~\cite{wangpartition} to improve multimodal adaptation.

Different from existing multimodal TTA methods that mainly consider multiple sensory modalities such as images and point clouds or handle corrupted modalities, our work specifically investigates text-guided medical segmentation under simultaneous visual domain shifts and missing textual guidance.}}

\subsection{TTA with Missing Modalities}
{\color{black}{Missing modalities can degrade multimodal fusion and representation learning. Existing methods primarily address this challenge during training through modality reconstruction~\cite{Zhang2026R2ScP} , shared representation learning~\cite{Du2026DyMo} , and knowledge distillation~\cite{zhuang2025cmad}.
In contrast, TTA operates on unlabeled test data with a pretrained source model, without prior retraining for different missing-modality patterns, making this challenge more difficult.


Recent studies have begun addressing missing modalities during TTA. MiDl~\cite{ramazanova2025test} handles missing modalities in egocentric videos through mutual information minimization and self-distillation without retraining the source model. SuMi~\cite{guosmoothing} addresses missing modalities and multimodal corruptions through distribution-shift smoothing, unimodal-assisted sample selection, and cross-modal mutual information sharing. However, multimodal TTA for text-guided polyp segmentation remains largely unexplored.}}

\section{Method}

\subsection{Task Description and Method  Overview}

Multimodal test-time adaptation is to adapt a multimodal model $\mathcal{F}_\theta$ trained on the source domain $\mathcal{D}^s$ to multiple changed target datasets $\mathcal{D}^t$=$\{D_i^t\}_{i=1}^M$, where $M$ is the number of domains, and $D_i^t=\{I^{t,j}_i\}_{j=1}^{N_i}$ denotes the unlabeled sample sets with a size of $N_i$ in the $i$-th target domain.

\begin{figure}[!htp]
\center
  \includegraphics[width=1\linewidth]{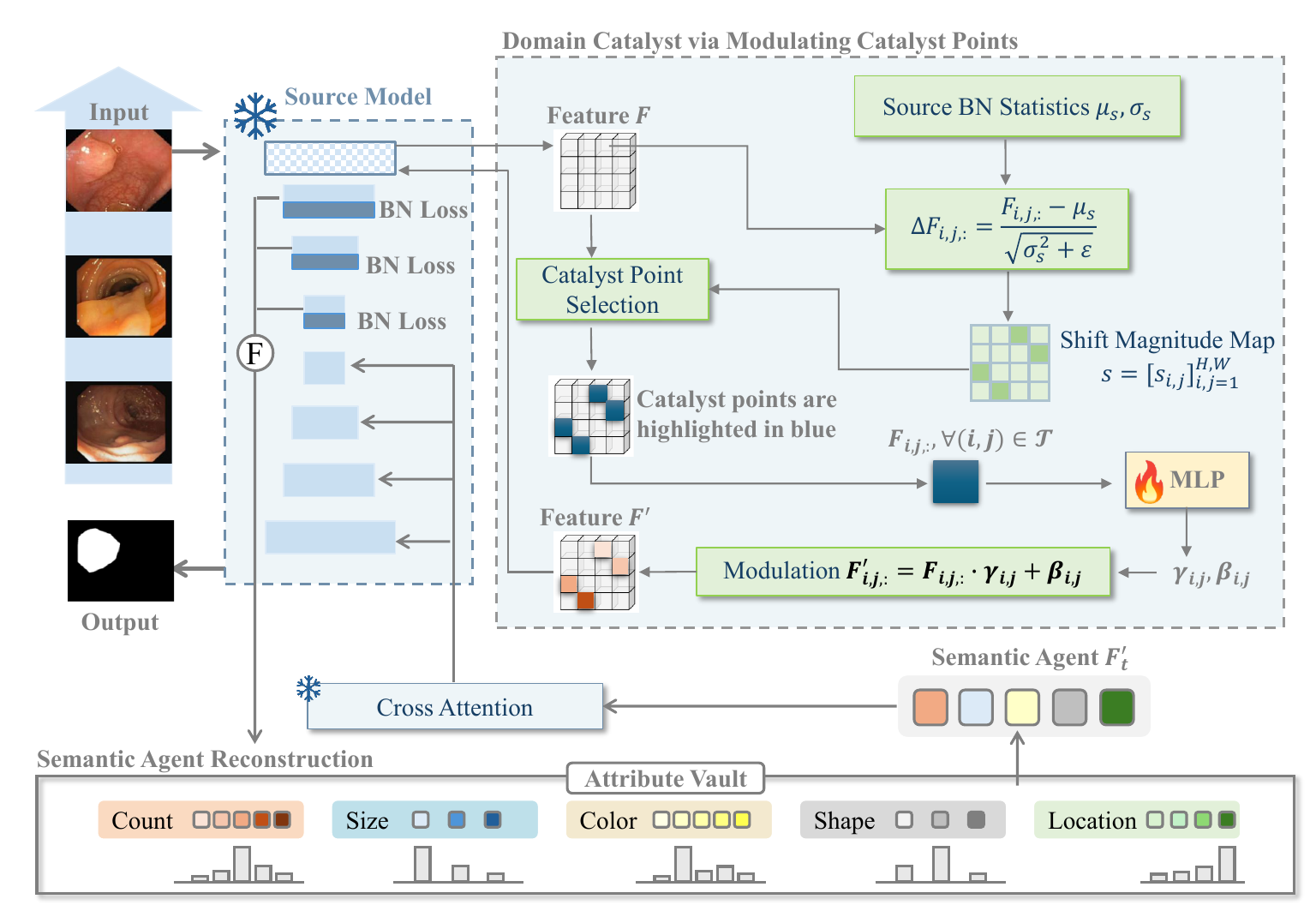}
  \caption{The MMPS-TTA model. {\color{black}{Domain Catalyst selectively modulates distribution-shift-sensitive points in shallow-layer features. Semantic Agent reconstructs the semantic representations when textual input is unavailable.
  }}
}
  \label{fig:Main}
\end{figure}

In multimodal polyp segmentation task, domain shift and  text missing emerge as the two dominant challenges. Domain shift leads to substantial performance drops when the visual appearance or imaging conditions deviate from the source domain, while text missing further renders the model ineffective.
Therefore, {\color{black}{we propose MMPS-TTA (Fig. \ref{fig:Main}) to address two important issues.}}
\textbf{First}, to tackle domain shift, MMPS-TTA designs domain catalyst strategy.
Unlike conventional adaptation methods that operate at the channel level or on the entire feature map, our approach selectively modulates catalyst points that exhibit large distribution discrepancies with respect to source-domain statistics in shallow-layer features, thereby maintaining source-aligned representations throughout the network and improving inference reliability under domain shift.
\textbf{Second}, to handle text missing, MMPS-TTA reconstructs a semantic agent based on attribute vault. The attribute vault stores all possible values for key attributes such as lesion count, size, color, shape, and location.
{\color{black}{Missing textual information is reconstructed by selecting the candidate attribute with the highest image-text compatibility score from the frozen cross-attention module in each attribute category and combining the selected attribute embeddings into a semantic representation, enabling the multimodal model to perform segmentation without the textual input.}}
\subsection{MMPS-TTA}
The MMPS-TTA is described in the Alg. \ref{alg:MMPS-TTA}.
Specifically, given a test image $I$, the frozen source-domain model $\mathcal{F}_{\theta^\star}$ first extracts the shallow representation $F$ through the first encoder layer $\mathcal{E}_1$.
To mitigate domain discrepancy, $\textit{DomainCatalyst}_\phi$ identifies distribution-shift-sensitive catalyst points in the shallow feature $F$ based on the discrepancy between target features and frozen source-domain batch normalization (BN) statistics, and selectively modulates these points to generate a refined feature $F'$.
The updated representation is then propagated through the remaining encoder layers $\{\mathcal{E}_i\}_{i=2}^{L}$, where $L$ is the max layer number, and multi-level features are aggregated to obtain the fused visual embedding $F_v$.

In the absence of textual modality, \textit{SemanticAgentRecon} is introduced to approximate the missing text representation.
Specifically, it reconstructs a semantic agent $F'_t$ by feeding the visual representation $F_v$ and candidate attribute descriptions from the attribute vault into the frozen cross-attention module of the source multimodal model, and selecting attributes according to the compatibility score.

To align the target-domain representation with the source distribution, a source-target alignment loss $\mathcal{L}$ is formulated based on the layer-wise mean and variance statistics.
\begin{equation}
\mathcal{L} = \sum_{l=2}^{L}
\left[
\log \frac{\sigma_s^l}{\sigma_t^l}
+ \frac{ (\sigma_t^l)^2 + (\mu_t^l - \mu_s^l)^2 }{ 2 (\sigma_s^l)^2 }
- \frac{1}{2}
\right]
\end{equation}
where $\mu_s^l$ and $\sigma_s^l$ denote the source-domain mean and standard deviation statistics at the $l$-th layer, while $\mu_t^l$ and $\sigma_t^l$ represent the corresponding target-domain statistics.
The loss ensures that, after modulating the first-layer features of target-domain test images, the BN statistics in all subsequent layers match those of the source-domain model.

The domain catalyst parameters $\phi$ are updated via gradient descent with learning rate $\eta$ after each test sample and retained for the next test sample, with no second forward pass or per-sample and per-domain reset.


\begin{algorithm}[!htp]
\footnotesize
\captionsetup{font=footnotesize}
\caption{MMPS-TTA.}
\renewcommand{\algorithmicrequire}{\textbf{Input:}}
\renewcommand{\algorithmicensure}{\textbf{Output:}}
\label{alg:MMPS-TTA}
\begin{algorithmic}[1]
\Require Test image $I$, the frozen source-domain model $\mathcal{F}_{\theta^\star}$ with encoder $\{\mathcal{E}_i\}_{i=1}^L$ and decoder $\mathcal{D}$, source-domain BN statistics $\mu_s,\sigma_s$, and attribute vault $\{\textit{Attr}_n\}_{n=1}^N$.
\Ensure Segmentation Map $M$.

\State $F = \mathcal{E}_1(I)$ \Comment{ \footnotesize{$F$ is the first-layer feature}}
\State
$F' = \textit{DomainCatalyst}_\phi(F,\mu_s,\sigma_s)$\Comment{ \footnotesize{Domain catalyst}}

\State $\{F_i\}_{i=2}^L = \mathcal{E}_{2,\cdots,L}(F')$ \Comment{ \footnotesize{Feature propagation layer by layer}}
\State $F_v = \textit{Fusion}(\{F_i\}_{i=2}^L)$ \Comment{ \footnotesize{Feature fusion}}

\State $F'_t = \textit{SemanticAgentRecon}(F_v,\{\textit{Attr}_n\}_{n=1}^N)$
\Statex \hspace{1em} \Comment{\footnotesize Semantic agent reconstruction}

\State $M = \mathcal{D}(F_v, F'_t)$ \Comment{\footnotesize{Decode to segmentation map}}

\State $\mathcal{L} = \sum_{l=2}^{L} \left[
    \log \frac{\sigma_s^l}{\sigma_t^l}
    + \frac{ (\sigma_t^l)^2 + (\mu_t^l - \mu_s^l)^2 }{ 2 (\sigma_s^l)^2 }
    - \frac{1}{2}
\right]$
\Statex \hspace{1em} \Comment{\footnotesize Source-target distribution alignment loss}


\State $\phi \leftarrow \phi - \eta \nabla_\phi \mathcal{L}$ \Comment{\footnotesize{ Single-step update $\phi$}}
\State \textbf{return} $M$.
\end{algorithmic}
\end{algorithm}
\subsection{Domain Catalyst via Modulating Catalyst Points}

{\textcolor{black}{Domain shift causes discrepancies between target-domain features and source-domain statistics. NOTE~\cite{gong2022note} addresses such discrepancies through instance-aware normalization using source-domain BN statistics. TTN~\cite{lim2023ttn} highlights varying domain-shift sensitivities across network layers, while L-TTA~\cite{shin2024ltta} demonstrates the effectiveness of lightweight shallow-layer adaptation.
These studies motivate the selective modulation of distribution-shift-sensitive catalyst points in first-layer features to align target-domain representations with source-domain statistics, thereby mitigating domain shift while preserving high-level semantics and improving compatibility with the frozen source model.}}

To accomplish this goal, we consider two key aspects: where to modulate and how to modulate.
For the first aspect, we identify catalyst points according to their distribution discrepancy with respect to source-domain BN statistics. Specifically, the standardized residual between each spatial feature and the source-domain statistics is calculated, and locations with the largest shift magnitude are selected as catalyst points.
For the second aspect, each selected catalyst point is modulated through a lightweight MLP-based affine transformation. The modulation is optimized by minimizing the source-target distribution alignment loss, encouraging subsequent-layer statistics to approach those of the frozen source-domain model.


\subsubsection{Distribution-Shift-Sensitive Catalyst Point Selection}

Given the first-layer feature map $F\in\mathbb{R}^{H\times W\times C}$, we utilize the frozen source-domain BN statistics to measure the distribution discrepancy of each spatial location.
For the feature vector $F_{i,j,:}$ at each  spatial location, the standardized shift vector is calculated as:

\begin{equation}
\Delta F_{i,j,:}
=
\frac{F_{i,j,:}-\mu_s^1}
{\sqrt{( \sigma_s^1)^2+\epsilon}}
\end{equation}

The $\ell_2$ norm measures the magnitude of the shift vector, reflecting the local deviation from the source-domain distribution and forming a shift magnitude map ${s}=[s_{i,j}]_{i,j=1}^{H,W}$.
\begin{equation}
s_{i,j}
=
\left\|
\Delta F_{i,j,:}
\right\|_2,
\quad
\forall i\in[1,H], j\in[1,W]
\end{equation}

The Top-$K$ locations with the largest shift magnitude are selected as catalyst points.

\begin{equation}
\mathcal{T}
=
\left\{
(i,j)
\mid
s_{i,j}\in \operatorname{TopK}(s)
\right\}
\end{equation}

\subsubsection{Affine Modulation}
For each selected pixel features  for $F$ with the index in $\mathcal{T}$, a MLP layer with the parameter $\phi$ is applied to generate the  scaling ($\gamma$) and shifting ($\beta$) parameters.
\begin{equation}
[\gamma_{i,j}, \beta_{i,j}]=\textit{MLP}_{\phi}(F_{i,j,:}),\forall (i,j)\in \mathcal{T}
\end{equation}

Then,  affine modulation  is applied to modulate the selected pixel feature.
\begin{equation}
\quad
F_{i,j,:}'= \gamma_{i,j} \odot F_{i,j,:} + \beta_{i,j}, \quad \forall (i,j) \in \mathcal{T}
\end{equation}

The original first-layer  feature  $F$ is updated at the selected pixel indices
$\mathcal{T}$ with the modulated features, while the remaining pixels remain unchanged.
\begin{equation}
F' =
\begin{cases}
F'_{i,j,:}, & (i,j) \in \mathcal{T} \\
F_{i,j,:}, & \text{otherwise}
\end{cases}, \quad \forall i \in [1,H], j \in [1,W]
\end{equation}

Finally, the updated feature $F'$ is  propagated back to the first layer.


An overview of domain catalyst is illustrated in the Alg.  \ref{alg:DomainCatalyst}.

\begin{algorithm}[!htp]
\footnotesize
\captionsetup{font=footnotesize}
\renewcommand{\algorithmicrequire}{\textbf{Input:}}
\renewcommand{\algorithmicensure}{\textbf{Output:}}
\caption{Domain Catalyst.}
\label{alg:DomainCatalyst}
\begin{algorithmic}[1]

\Require The first-layer feature $F$ and source-domain BN statistics $\mu_s^1,\sigma_s^1$.
\Ensure Modulated first-layer feature $F'$.

\State

$\Delta F_{i,j,:}
=
\frac{F_{i,j,:}-\mu_s^1}
{\sqrt{(\sigma_s^1)^2+\epsilon}},
\quad
\forall i\in[1,H],\,j\in[1,W]$

\State

$s_{i,j}
=
\left\|\Delta F_{i,j,:}\right\|_2,
\quad
\forall i\in[1,H],\,j\in[1,W]$

\State
$\mathcal{T}
=
\{(i,j)\mid s_{i,j}\in\operatorname{TopK}(s)\}$

\State
$[\gamma_{i,j},\beta_{i,j}]
=
\operatorname{MLP}_{\phi}(F_{i,j,:}),
\quad
\forall(i,j)\in\mathcal{T}$

\State
$F'_{i,j,:}
=
\gamma_{i,j}\odot F_{i,j,:}+\beta_{i,j},
\quad
\forall(i,j)\in\mathcal{T}$

\State
$F'
=
\begin{cases}
F'_{i,j,:}, & (i,j)\in\mathcal{T},\\
F_{i,j,:}, & \text{otherwise},
\end{cases}
\quad
\forall i\in[1,H],\,j\in[1,W]$

\State \textbf{return} $F'$.

\end{algorithmic}
\end{algorithm}

\subsection{Semantic Agent Reconstruction from Attribute Vault}
\textcolor{black}{The semantic agent  is reconstructed by selecting the candidate attribute with the highest image-text compatibility score from each category using the frozen cross-attention module and concatenating the selected attribute embeddings to guide segmentation. However, these scores reflect relative compatibility rather than guaranteed semantic correctness.}

\subsubsection{Attribute Vault Construction}
Attribute vault organizes the attributes into five distinct categories, including count, size, color, shape, and location.
Each attribute category captures the full range of possible textural descriptions associated with that attribute. For instance, the size attribute indicates whether a lesion is large, medium, small, or tiny, while the location attribute describes whether it is situated at the top, bottom, center, or other relevant regions.
\textcolor{black}{The text encoder $\mathcal{E}_T$ encodes each attribute phrase, which includes ``polyp'' to preserve lesion-related semantics.}
\begin{equation}
F_t^n=\mathcal{E}_T (\textit{Attr}_n), \forall n \in [1,N]
\end{equation}
where $\textit{Attr}_n$ is the text set of the $n$-th attribute, $F_t^n$ is the corresponding text feature.

\subsubsection{Semantic Agent Reconstruction}

For each category $n$ with $L^n$ candidate attributes, the candidate text with the highest image-text compatibility score produced by the frozen cross-attention module is selected as the reconstructed semantic agent.

Specifically, the visual representation $F_v$ is projected as query features and the textual attribute representation $F_t^{n,j}$ is projected as key features.
\begin{equation}
Q_v=P_v(F_v),\\
K_t^{n,j}=P_t(F_t^{n,j}),\quad\forall j\in[1,L^n]
\end{equation}
where $P_v(\cdot)$ and $P_t(\cdot)$ denote the visual query projection and textual key projection learned by the source cross-attention module.

The compatibility score between the visual representation and the $j$-th candidate attribute in the $n$-th category is calculated {\color{black}{by averaging the pre-softmax cross-attention logits across spatial positions.}}
\begin{equation}
\color{black}
r_{n,j}=\textit{mean}(\frac{Q_v(K_t^{n,j})^{T}}{\sqrt{d}}),\quad\forall j\in[1,L^n]
\end{equation}
where {\textcolor{black}{$\textit{mean}(\cdot)$ is the spatial average operation,}} and $d$ is the dimension of the query/key features.


The text embedding $\hat{F}_t^n$ with the the highest cross-attention score is selected as the agent of the $n$-th category attribute.

\begin{equation}
\hat{F}_t^n=F_t^{n,j^{\star}}, \textit{where}\quad j^{\star}=\arg\max_j r_{n,j}
\end{equation}

The reconstructed agent across all attribute categories is then concatenated along the token dimension, forming a semantic agent $F'_t$ that describes the image.
\begin{equation}
F'_t=Concat(\{\hat{F}_t^n\}_{n=1}^{N})
\end{equation}


An overview of semantic agent reconstruction is illustrated in Alg.  \ref{alg:SemanticAgentRecon}.

\begin{algorithm}[!htp]
\footnotesize
\captionsetup{font=footnotesize}
\renewcommand{\algorithmicrequire}{\textbf{Input:}}
\renewcommand{\algorithmicensure}{\textbf{Output:}}
\caption{Semantic Agent Reconstruction.}
\label{alg:SemanticAgentRecon}
\begin{algorithmic}[1]
\Require Fused visual feature $F_v$, attribute vault $\{\textit{Attr}_n\}_{n=1}^N$
\Ensure Semantic agent $F'_t$.

\For{each $n\in[1,N]$}

    \State $F_t^n=\mathcal{E}_T(\textit{Attr}_n)$

    \For{each candidate attribute $j\in[1,L^n]$}

        \State {$Q_v=P_v(F_v)$}

        \State {$K_t^{n,j}=P_t(F_t^{n,j})$}

        \State

        $r_{n,j}
        =\textit{mean}(
        \frac{
        Q_v(K_t^{n,j})^T
        }
        {\sqrt{d}})$

    \EndFor

    \State $j^\star=\arg\max_j r_{n,j}$

    \State $\hat{F}_t^n=F_t^{n,j^\star}$

\EndFor

\State $F'_t=Concat(\{\hat{F}_t^n\}_{n=1}^{N})$

\State \textbf{return} $F'_t$.

\end{algorithmic}
\end{algorithm}

\section{Experiments}
\subsection{Dataset and Evaluation Metrics}
Four polyp segmentation datasets, denoted as domain A (BKAI-IGH-NeoPolyp \cite{ngoc2021neounet}), B (CVC-ClinicDB \cite{bernal2015wm}), C (ETIS-LaribPolypDB \cite{silva2014toward}), and D
(Kvasir-Seg \cite{jha2019kvasir}), are used to assess the performance.
The numbers of their samples are 1,000, 612, 196, and 1,000, respectively. The corresponding structured lesion-attribute texts are derived from \cite{poudel2024exploring}.
Three evaluation  metrics are utilized, including dice similarity coefficient ($\textit{DSC}$), enhanced-alignment metric ($E^{max}_{\phi}$) \cite{fan2018enhanced}, and structural similarity metric ($S_\alpha$) \cite{fan2017structure}.

\subsection{Implementation Details}
The method is implemented in PyTorch on a PC with an NVIDIA RTX 3090 GPU. Input images are resized to $352\times352$, the batch size is set to 1, and the learning rate is set to $\eta = 0.01$.
The source-domain model is built upon the well-known polyp segmentation network PraNet \cite{fan2020pranet} with a Res2Net backbone \cite{gao2019res2net}. The number of feature layers is set to $L = 4$.
For domain catalyst, the Top-$K$ value for selecting distribution-shift-sensitive catalyst points is fixed at $K=1024$.
Structured lesion-attribute texts \cite{poudel2024exploring} are incorporated into the decoder via an image-text cross-attention strategy, as described in LanGuideMedSeg \cite{zhong2023ariadne}. An example of the structured lesion-attribute text used in the source-domain model is ``one small pink circle polyp, located in right of the image".
The attribute vault supporting textual reconstruction is organized into five categories $N = 5$, namely count, size, color, shape, and location. Specifically,  count text: [``One", ``Two", $\cdots$, ``Twelve"];
size text: [``large", ``medium", ``small", ``tiny"];
color text: [``black", ``brown", $\cdots$];
Shape text: [``circle", ``ear", ``end", ``flat", $\cdots$];
Location text: [``top", ``bottom", ``bottom left", $\cdots$].
For the first four categories, the term ``polyp" is placed at the end of the text.
For the last category, ``polyp at" is prepended as a prefix.
The number of the attribute values  in each attribute class $L^1$--$L^5$ are 12, 4, 14, 24, and 9, respectively.
\subsection{Comparison Experiments}
\subsubsection{Comparison Methods}
We compare our MMPS-TTA with the ``No Adapt" model, which directly applies the source-domain multimodal model to the target domain, as well as with several existing TTA methods.
{\color{black}{Since existing TTA methods do not provide mechanisms for handling missing text, we assume that textual information is fully available during comparison and reimplement all baseline methods following the implementation details, optimization strategies, and hyperparameter settings of their original papers as closely as possible.}}
\subsubsection{Quantitative Analysis}
In Table \ref{tab:PolypCompText},  ``Domain X/Rest" indicates that the model trained on Domain X is continuously adapted to the remaining three domains without resetting between domains. 
From the average results, our MMPS-TTA with original text guidance achieves an outstanding average $\textit{DSC}$ of 82.63\%, an $E^{max}_{\phi}$ of 90.58\%, and an $S_\alpha$ of 86.99\%.
Compared with the ``No Adapt'' model, our method improves the three metrics by 3.72\%, 2.61\%, and 2.26\%, respectively, demonstrating the effectiveness of test-time adaptation under domain shifts.
During forward propagation, source-domain statistics are used to normalize the current features. If the feature distribution of the test image deviates significantly from the source domain, normalization can introduce substantial interference. By aligning the test image features closer to the source-domain distribution through the domain catalyst strategy, such interference is greatly reduced, enabling more stable and reliable test-time inference.
Compared with other TTA methods, our approach  brings the test image features closer to the source-domain model distribution by modifying a few distribution-shift-sensitive catalyst points, achieving superior results.

Moreover, a semantic agent is employed to represent the reconstructed text embeddings when textual input is missing at test time.
Compared to using the ground-truth text, this method incurs only 0.19\%, 0.10\%, and 0.08\% performance drops across the three metrics, demonstrating the effectiveness of the semantic agent reconstruction.

\begin{table*}[!htp]
\caption{{\color{black}{Comparison of segmentation performance and computational cost across TTA methods. }}}
\centering
\resizebox{1\linewidth}{!}
{
\begin{tabular}{*{19}{c}}

\toprule
\multirow{2}{*}{Methods}
& \multicolumn{3}{c}{Domain A/Rest}
& \multicolumn{3}{c}{Domain B/Rest}
& \multicolumn{3}{c}{Domain C/Rest}
& \multicolumn{3}{c}{Domain D/Rest}
& \multicolumn{3}{c}{\textbf{Average}}
& \multicolumn{3}{c}{\textbf{Cost}}\\

\cmidrule(r){2-4}
\cmidrule(r){5-7}
\cmidrule(r){8-10}
\cmidrule(r){11-13}
\cmidrule(r){14-16}
\cmidrule(r){17-19}

& $\textit{DSC}$ & $E^{max}_{\phi}$ & $S_\alpha$
& $\textit{DSC}$ & $E^{max}_{\phi}$ & $S_\alpha$
& $\textit{DSC}$ & $E^{max}_{\phi}$ & $S_\alpha$
& $\textit{DSC}$ & $E^{max}_{\phi}$ & $S_\alpha$
& $\textit{DSC}$ & $E^{max}_{\phi}$ & $S_\alpha$
& Mem(GB)$\downarrow$
& GFLOPs$\downarrow$
& FPS$\uparrow$\\

\midrule

No Adapt
&76.92&86.81&82.18
&81.04&89.07&86.17
&81.84&89.81&85.97
&75.84&86.19&84.60
&78.91&87.97&84.73
&1.27&31.34&19.12\\

\midrule

Tent\cite{wang2021tent}(ICLR21)
&76.56&86.55&82.03
&76.53&85.30&83.76
&81.08&89.45&85.53
&62.36&73.78&76.62
&74.12&83.76&81.98
&2.10&31.43&18.55\\

CoTTA\cite{wang2022continual}(CVPR22)
&41.42&65.99&61.68
&57.31&74.53&71.80
&46.94&68.57&65.78
&42.40&59.54&61.25
&47.02&67.16&65.13
&3.99&1106.44&2.60\\

SAR\cite{niu2023SAR}(ICLR23)
&76.43&86.48&81.92
&76.47&85.29&83.65
&81.07&89.45&85.53
&61.36&72.87&76.08
&73.83&83.52&81.80
&2.11&62.86&6.46\\

DA\cite{zhang2023domainadaptor}(ICCV23)
&74.80&83.85&82.33
&65.05&73.82&74.26
&69.84&80.86&81.78
&57.27&65.91&67.05
&66.74&76.11&76.35
&2.81&63.03&2.74\\

TIPI\cite{nguyen2023tipi}(CVPR23)
&77.19&86.60&82.60
&81.32&89.91&85.85
&79.12&87.89&84.55
&75.21&86.24&82.90
&78.21&87.66&83.98
&2.29&156.99&3.51\\

VPTTA\cite{chen2024each}(CVPR24)
&78.35&87.00&83.79
&83.80&91.19&87.85
&85.06&92.42&88.30
&77.73&87.52&85.60
&81.24&89.53&86.39
&2.43&62.88&5.98\\

PASS\cite{zhang2025pass}(TMI25)
&74.98&84.09&82.39
&65.75&75.01&74.55
&70.18&84.83&81.28
&57.80&66.37&67.21
&67.18&77.57&76.36
&2.89&112.85&2.70\\

GraTa\cite{chen2025gradient}(AAAI25)
&77.04&86.80&82.31
&77.27&86.02&84.00
&81.44&89.73&85.73
&63.41&74.74&77.24
&74.79&84.32&82.32
&3.17&282.24&2.04\\

A3-TTA\cite{wu2025a3}(TIP25)
&70.49&80.95&78.98
&74.51&84.25&82.85
&72.07&82.28&81.11
&73.88&84.26&83.48
&72.75&82.93&81.62
&2.52&132.97&4.05\\

SicTTA\cite{wu2026sictta}(MedIA26)
&73.24&82.83&81.05
&64.01&72.98&72.74
&52.16&60.38&61.08
&68.85&81.35&80.59
&66.43&75.40&75.90
&1.35&212.18&9.74\\

\midrule

MMPS-TTA
&\textbf{81.42}&\textbf{89.48}&\textbf{85.31}
&\textbf{84.07}&\textbf{91.66}&\textbf{87.99}
&\textbf{85.54}&\textbf{92.77}&\textbf{88.53}
&\textbf{79.50}&\textbf{88.41}&\textbf{86.14}
&\textbf{82.63}&\textbf{90.58}&\textbf{86.99}
&1.82&56.19&7.24\\

with Original Text
&&&&&&&&&&&&&
{$_{\uparrow3.72\%}$}
&{$_{\uparrow2.61\%}$}
&{$_{\uparrow2.26\%}$}
&&&\\

\midrule

MMPS-TTA
&81.26&89.45&85.20
&84.02&91.52&87.89
&85.41&92.69&88.51
&79.06&88.27&86.02
&82.44&90.48&86.91
&1.89&56.74&7.32\\

with Reconstructed Text
&&&&&&&&&&&&&
{$_{\downarrow0.19\%}$}
&{$_{\downarrow0.10\%}$}
&{$_{\downarrow0.08\%}$}
&&&\\

\bottomrule
\end{tabular}
}
\label{tab:PolypCompText}
\end{table*}

\subsubsection{Qualitative Analysis}
\begin{figure}[!htp]
\center
  \includegraphics[width=1\linewidth]{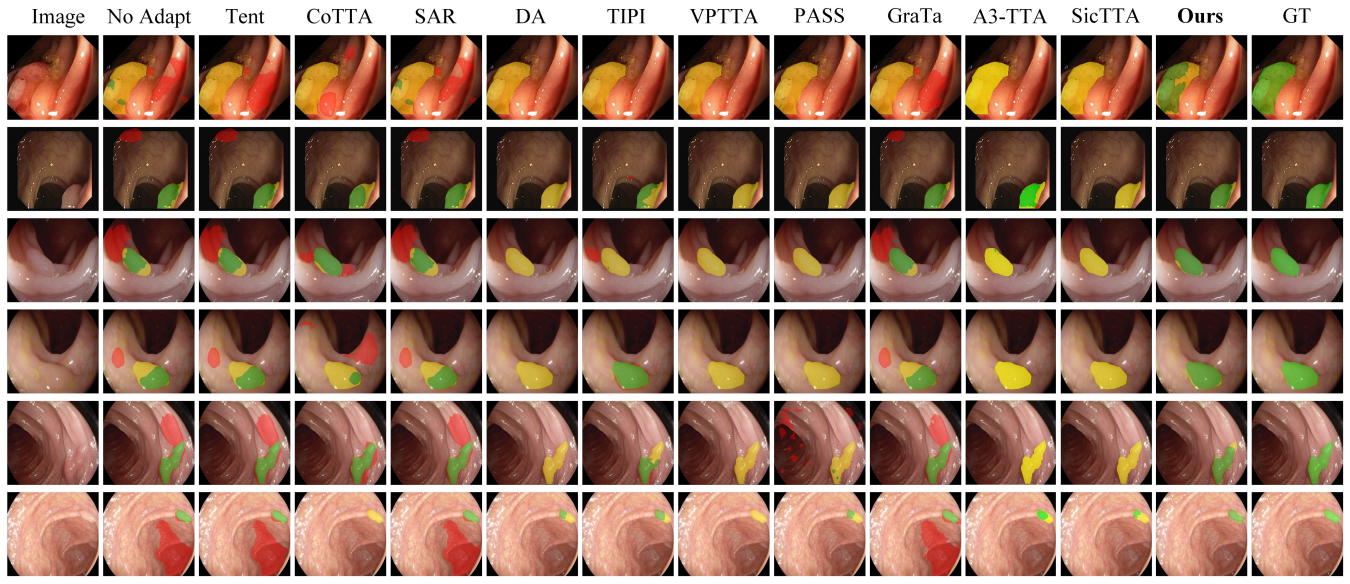}
  \caption{Visual comparison.}
  \label{fig:prediction}
\end{figure}

Fig. \ref{fig:prediction} offers a visual comparison that includes the original image, each method's prediction overlaid with an error map where green denotes true positives, red denotes false positives, and yellow denotes false negatives, as well as the corresponding ground truth (GT). Note that the original text is used in this experiment to specifically evaluate the model's adaptability to domain shifts.

``No Adapt" produces severe missing and incorrect predictions across all samples, indicating that the model becomes highly unreliable under strong domain shift. Tent\cite{wang2021tent}, CoTTA\cite{wang2022continual}, SAR\cite{niu2023SAR} and GraTa\cite{chen2025gradient} exhibit pronounced false positives indicated by red  and frequently activate on highlights, folds or texture noise. DA\cite{zhang2023domainadaptor}, TIPI\cite{nguyen2023tipi}, VPTTA\cite{chen2024each}, PASS\cite{zhang2025pass}, A3-TTA\cite{wu2025a3}, and SicTTA\cite{wu2026sictta} tend to miss polyps more often  and struggle to respond to low-contrast lesions or regions with weak boundaries indicated by yellow. Overall, each method demonstrates distinct failure patterns, which together highlight their limitations in handling cross-domain style variations, complex textures and subtle lesion boundaries.

In  contrast, our method consistently demonstrates superior performance across these diverse and challenging cases by reducing both false negatives and false positives.
In cases where other methods miss polyps or misidentify non-polyp regions as polyps, our approach accurately localizes the polyp, as shown in row 1. When competing methods produce fragmented or incomplete masks, our model accurately captures the entire polyp region with high fidelity to the ground truth, as illustrated in rows 2-4. Notably, even for subtle or hard-to-detect polyps where most methods fail, our approach reliably identifies and segments the lesion with minimal error, as shown in rows 5-6. This strong qualitative evidence highlights the effectiveness of our domain catalyst strategy, which modulates catalyst points to accelerate the domain shift, enabling more precise and robust adaptation that corrects for domain discrepancies without sacrificing segmentation accuracy.
\subsubsection{Cost Analysis}
{\color{black}{To evaluate the computational efficiency of MMPS-TTA, we compare the GPU memory consumption,  computational complexity, and inference speed with representative TTA methods.}}
As reported in Table \ref{tab:PolypCompText}, MMPS-TTA achieves a favorable trade-off between adaptation effectiveness and computational cost.
Although the proposed framework introduces additional feature modulation and semantic reconstruction operations, it avoids updating the entire model and only optimizes a small number of parameters in the domain catalyst. Consequently, MMPS-TTA requires only 1.89 GB GPU memory and {\color{black}{56.74}} GFLOPs, which are comparable to lightweight TTA methods while significantly lower than computationally intensive approaches such as CoTTA, TIPI, PASS, GraTa, A3-TTA and SicTTA. Regarding inference speed, MMPS-TTA achieves 7.32 FPS, outperforming most model adaptation methods. The remaining computational overhead mainly comes from the catalyst point selection process.
\subsection{Ablation Study}
\subsubsection{Effectiveness of Domain Catalyst}
Table \ref{tab:PolypCompText} shows the effectiveness of domain catalyst via the comparison between ``No Adapt" and ``MMPS-TTA with Original Text".
The performance is comprehensively improved from 78.91\% $\textit{DSC}$, 87.97\% $E_{\phi}^{max}$, and 84.73\% $S_{\alpha}$ to 82.63\% $\textit{DSC}$, 90.58\% $E_{\phi}^{max}$, and 86.99\% $S_{\alpha}$.

\begin{figure}
\center
  \includegraphics[width=0.75\linewidth]{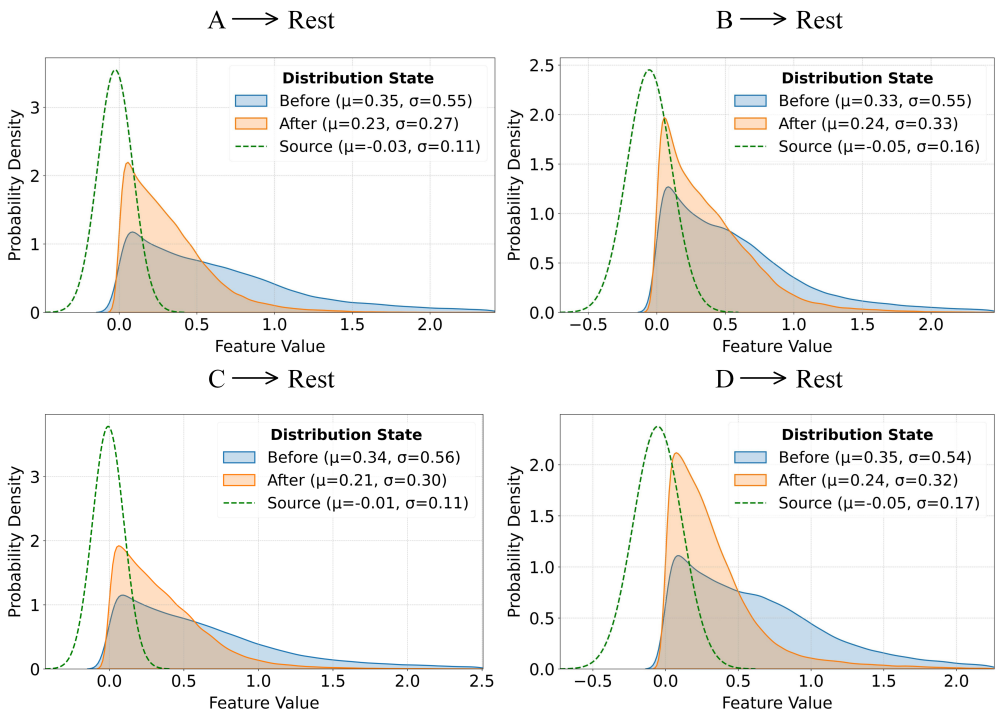}
  \caption{Target feature distribution changes before and after domain catalyst, relative to the source-domain model. Each subplot shows continual adaptation from one source domain to the other three domains without resetting.}
  \label{fig:domainshift}
\end{figure}

Fig. \ref{fig:domainshift} demonstrates the effectiveness of domain catalyst by visualizing the fourth layer feature distribution alignment across four different source-target domain shifts.
A consistent pattern is clearly visible. The initial ``Before" distribution (blue) is always broad and misaligned with the respective ``Source" distribution (green). After our single-step adaptation, the ``After" distribution (orange) consistently becomes much narrower and its central tendency shifts significantly closer to the source distribution. This recurring transformation from a wide, displaced distribution to a more concentrated and aligned one proves that domain catalyst is a general strategy capable of effectively mitigating domain discrepancy.

\begin{figure}[!htp]
\center
  \includegraphics[width=0.8\linewidth]{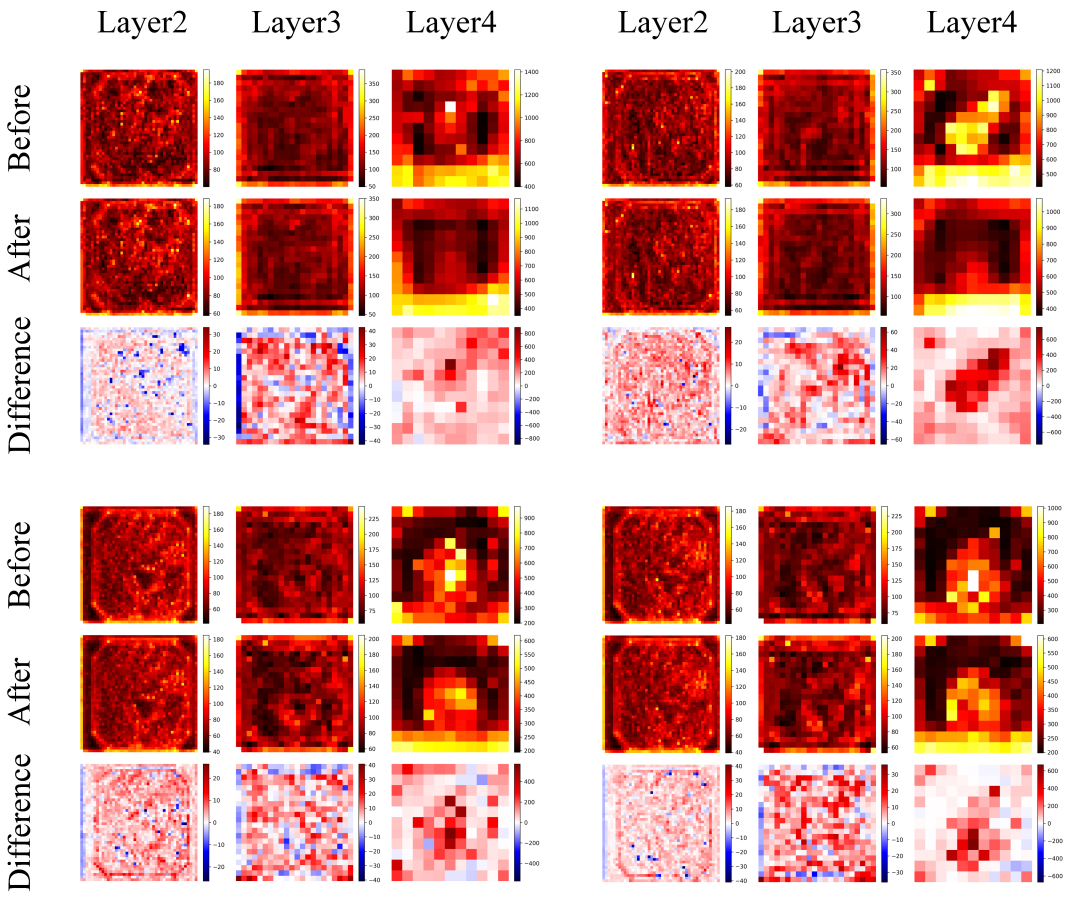}
  \caption{Hierarchical distance maps before and after adaptation respectively, and their difference maps.}
  \label{fig:outlier_map}
\end{figure}

Furthermore, Fig. \ref{fig:outlier_map} visualizes the distance between the target image feature statistics and the source domain's batch norm statistics across different layers (Layer2, Layer3, Layer4) before and after adaptation, respectively.
With increasing distance, the colors progress from black through red and yellow to white.
``Before" serves as a diagnostic baseline. It confirms that the discrepancy between the test sample's features and the source domain's statistics amplifies with network depth because the proportion of yellow and white gradually increase, indicating that the domain shift most severely corrupts the deeper, more abstract feature representations.
``After" visualizes the state of these feature maps after our domain catalyst. The distance maps, particularly in the deeper layers (Layer3 and Layer4), have become visibly ``darker" signifying a reduction in the overall distance to the source statistics.
This improvement is quantitatively captured in the ``Difference" shown in Fig. \ref{fig:outlier_map}, computed as ``Before" minus ``After". Positive values, indicated in red, signify a reduction in the deviation of features from the source-domain distribution, while negative values  indicate the opposite trend. After applying our domain catalyst, the features are brought closer to the source-domain distribution because there are clearly more red pixels than blue ones.
Although domain catalyst only intervenes at the shallow-layer Layer1, its corrective effects successfully propagate and amplify through the network. This proves that by modulating the catalyst point in the shallow-layer features, our method efficiently restores the integrity of the core feature representations in the deeper layers, which are most critical for the final segmentation task.

\subsubsection{Effectiveness of Semantic Agent Reconstruction}
Table \ref{tab:PolypCompText} shows the effectiveness of semantic agent reconstruction via the comparison between the last two rows.
The reconstructed text incurs only 0.19\%, 0.10\%, and 0.08\% performance drops across the three metrics compared with original text.

Furthermore, we compare the similarities between the original and reconstruct text features and each attribute category's anchor prototype, defined as the average of the text features within each category, as shown in Fig. \ref{fig:Motivation} (c). The results show that the reconstructed text (green) is closer to the original text (blue).

Both evidences demonstrate the effectiveness of the semantic agent reconstruction.

\begin{figure}[!htp]
\center
  \includegraphics[width=0.8\linewidth]{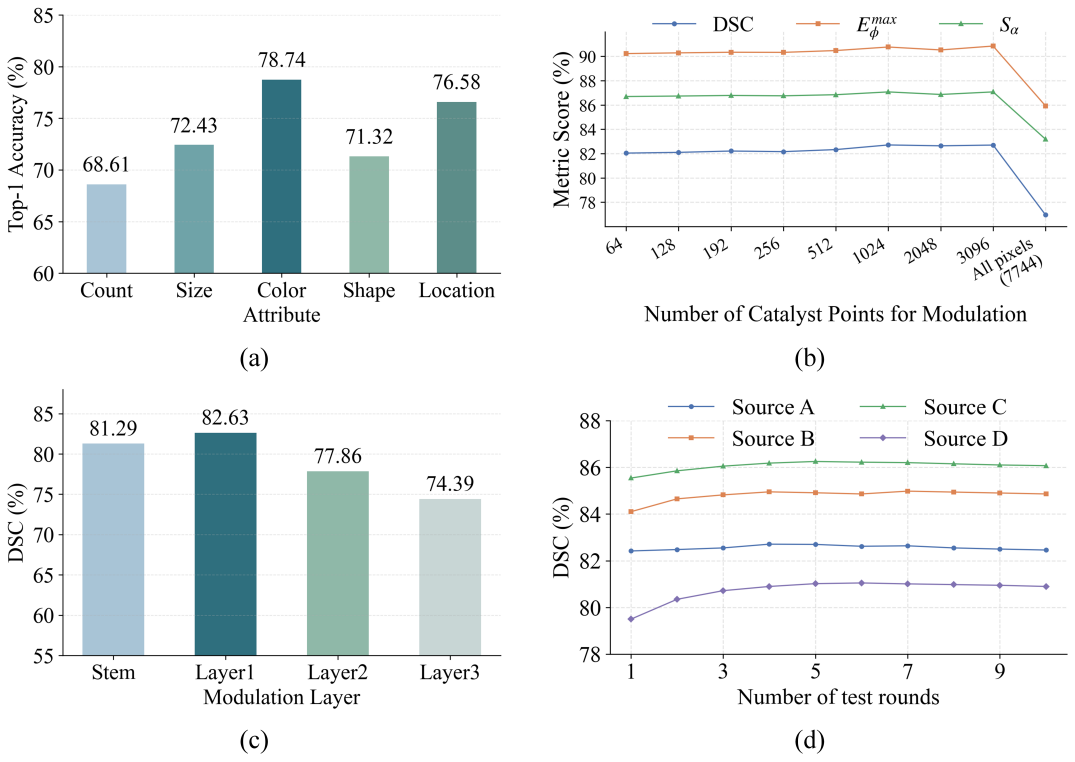}
  \caption{{\color{black}{(a) Top-1 retrieval accuracy of different  textual attributes in semantic agent reconstruction. (b)-(d) Performance sensitivity to the number of catalyst points, modulation stage, and  test rounds, respectively.}}}
  \label{fig:ablation}
\end{figure}

To evaluate whether the reconstructed semantic agent preserves lesion-related semantics, we compare the retrieved attributes with their ground-truth counterparts and report the Top-1 retrieval accuracy for five attribute categories: count, size, color, shape, and location. As shown in Fig.\ref{fig:ablation} (a), retrieval accuracy varies across attributes due to differences in their visual ambiguity. Color and location achieve relatively higher accuracy owing to their more distinctive visual cues, whereas count, size, and shape are more challenging because of their fine-grained variations. Nevertheless, the proposed semantic agent reconstruction can effectively recover lesion-related attributes, although the accuracy varies across categories.

\subsection{Ablation on Settings about Domain Catalyst}
To validate the effectiveness of our key design choices in domain catalyst, we conduct a series of ablation studies, with the results summarized in Table \ref{tab:ablation}.
\begin{table}[!htp]
\caption{Ablation study of key components in domain catalyst. }
\centering
\resizebox{0.8\linewidth}{!}
{
\begin{tabular}{ccccccccc}
  \toprule
   No. & Methods &  $DSC$ & $E^{max}_{\phi}$ & $S_\alpha$\\
\midrule
1&Catalyst point selection (Ours) &\textbf{82.63}&\textbf{90.58}&\textbf{86.99}\\
2&Random selection & 82.20 & 90.43 & 86.79\\
\midrule
3&Non-shared $\gamma$, $\beta$ (Ours) &\textbf{82.63}&\textbf{90.58}&\textbf{86.99}\\
4&Shared $\gamma$, $\beta$ & 81.23 & 89.59 & 86.28\\

  \bottomrule
  \end{tabular}}
\label{tab:ablation}
\end{table}
\subsubsection{Catalyst Point Selection vs. Random Selection}

From the comparison between No.1 and No.2, we validate the effectiveness of catalyst point selection. When replacing our selection strategy with random selection, the performance decreases from 82.63\% to 82.20\% in $\textit{DSC}$, accompanied by decreases in $E^{max}_{\phi}$ and $S_\alpha$ from 90.58\% to 90.43\% and from 86.99\% to 86.79\%, respectively.

These results demonstrate that selecting catalyst points according to their discrepancy with source-domain BN statistics is more effective than randomly modifying spatial locations.  The selected points capture larger distribution shifts and act as catalysts by propagating shallow-layer modulation to deeper representations, thereby promoting source-aligned feature distributions throughout the network and enabling more effective feature-level adaptation.

\subsubsection{Shared parameters vs. Non-shared parameters}
From the comparison between No.3 and No.4, we can find the effectiveness of our design, because the performance drops to 81.23\% $\textit{DSC}$, 89.59\% $E^{max}_\phi$, and 86.28\% $S_\alpha$ from 82.63\%, 90.58\%, and 86.99\% when replacing our fine-grained catalyst-point-wise modulation with a shared and global $\gamma$, $\beta$ for all  catalyst points.
\subsubsection{Influence of the number of  catalyst points}
{\color{black}{Fig.\ref{fig:ablation} (b) illustrates the impact of the number of catalyst points on segmentation performance.}} Model performance steadily improves as the number of catalyst points increases from 64, reaching its peak at 1024 pixels. Beyond this point, performance remains stable up to 3096 pixels, indicating that adding more pixels provides little additional benefit. A notable observation is the sharp drop in all metrics when all pixels are modulated as catalyst points, demonstrating that a non-selective strategy introduces undesired noise that harms the model. Overall, a selective strategy proves more effective. Modulating $K$=1024 catalyst points is identified as the optimal choice, capturing sufficient distribution-shift information without introducing unnecessary feature perturbations.


\subsubsection{Influence of the network layer used for domain catalyst}
{\color{black}{Fig.\ref{fig:ablation} (c) illustrates the impact of the network stage of domain catalyst on segmentation performance.
We apply our catalyst strategy at four depths, including the Stem block, Layer1, Layer2, and Layer3, using a consistent catalyst-point selection ratio, corresponding to 1024, 1024, 256, and 64 points, respectively.
Layer1 achieves the highest DSC of 82.63\%, while performance gradually decreases at deeper layers. These results indicate that adapting shallow-layer features is more effective in mitigating domain shifts while preserving high-level semantic information, confirming Layer1 as the most suitable stage for domain catalyst adaptation.}}


\subsection{Ablation on Settings about Semantic Agent Reconstruction}
\subsubsection{Influence of different proportion of original texts}
{\color{black}{To simulate varying levels of sample-level text availability, we evaluate the model using different proportions of original and reconstructed text across test samples.}}
As shown in the first group of Table \ref{tab:DifferentTextAbl}, the smooth and minimal performance decline from the 100\% ideal setting with
82.63\% $\textit{DSC}$
to the 100\% fully reconstructed setting with 82.44\% $\textit{DSC}$ confirms an important observation. Our semantic agent reconstruction provides highly effective semantic guidance and successfully narrows the gap between a text-rich source domain and a text-limited target domain. Even when the model uses only reconstructed text, the drop  is minimal.

%
\begin{table*}[!htp]
\caption{Ablation study of semantic agent reconstruction. }
\centering
\resizebox{1\linewidth}{!}
{
   \begin{tabular}{ccccccccccccccccc}

\hline\toprule
\multirow{2}{*}{\centering No.}&
   \multirow{2}{*}{\centering Methods}&\multicolumn{3}{c}{\centering Domain A/Rest } &\multicolumn{3}{c}{\centering Domain B/Rest } & \multicolumn{3}{c}{\centering Domain C/Rest } & \multicolumn{3}{c}{\centering Domain D/Rest}& \multicolumn{3}{c}{\centering \textbf{Average}}\\
   \cmidrule(r){3-5} \cmidrule(r){6-8} \cmidrule(r){9-11}\cmidrule(r){12-14}\cmidrule(r){15-17}
    & & $\textit{DSC}$ & $E^{max}_{\phi}$&$S_\alpha$
     & $\textit{DSC}$ & $E^{max}_{\phi}$&$S_\alpha$
     & $\textit{DSC}$ & $E^{max}_{\phi}$&$S_\alpha$
     & $\textit{DSC}$ & $E^{max}_{\phi}$&$S_\alpha$
     & $\textit{DSC}$ & $E^{max}_{\phi}$&$S_\alpha$\\
    \midrule

1&100\% original text
&\textbf{\textcolor{black}{81.42}}&\textbf{\textcolor{black}{89.48}}&\textbf{\textcolor{black}{85.31}}
&\textbf{\textcolor{black}{84.07}}&\textbf{\textcolor{black}{91.66}}&\textbf{\textcolor{black}{87.99}}
&\textbf{\textcolor{black}{85.54}}&\textbf{\textcolor{black}{92.77}}&\textbf{\textcolor{black}{88.53}}
&\textbf{\textcolor{black}{79.50}}&\textbf{\textcolor{black}{88.41}}&\textbf{\textcolor{black}{86.14}}
&\textbf{\textcolor{black}{82.63}}&\textbf{\textcolor{black}{90.58}}&\textbf{\textcolor{black}{86.99}}\\

2&50\% original text and 50\% reconstructed text
&\textcolor{black}{81.30}&\textcolor{black}{89.46}&\textcolor{black}{85.29}
&\textcolor{black}{84.04}&\textcolor{black}{91.64}&\textcolor{black}{87.97}
&\textcolor{black}{85.45}&\textcolor{black}{92.73}&\textcolor{black}{88.48}
&\textcolor{black}{79.31}&\textcolor{black}{88.33}&\textcolor{black}{86.03}
&\textcolor{black}{82.53}&\textcolor{black}{90.54}&\textcolor{black}{86.94}\\

3&25\% original text and 75\% reconstructed text
&\textcolor{black}{81.29}&\textcolor{black}{89.46}&\textcolor{black}{85.27}
&\textcolor{black}{84.00}&\textcolor{black}{91.60}&\textcolor{black}{87.95}
&\textcolor{black}{85.42}&\textcolor{black}{92.71}&\textcolor{black}{88.47}
&\textcolor{black}{79.20}&\textcolor{black}{88.19}&\textcolor{black}{85.98}
&\textcolor{black}{82.48}&\textcolor{black}{90.49}&\textcolor{black}{86.92}\\

4&1\% original text and 99\% reconstructed text
&\textcolor{black}{81.28}&\textcolor{black}{89.45}&\textcolor{black}{85.25}
&\textcolor{black}{83.98}&\textcolor{black}{91.57}&\textcolor{black}{87.94}
&\textcolor{black}{85.39}&\textcolor{black}{92.71}&\textcolor{black}{88.46}
&\textcolor{black}{79.15}&\textcolor{black}{88.14}&\textcolor{black}{85.96}
&\textcolor{black}{82.45}&\textcolor{black}{90.47}&\textcolor{black}{86.90}\\

 5&  100\% reconstructed text
&\textcolor{black}{81.26}&\textcolor{black}{89.45}&\textcolor{black}{85.20}
&\textcolor{black}{84.02}&\textcolor{black}{91.52}&\textcolor{black}{87.89}
&\textcolor{black}{85.41}&\textcolor{black}{92.69}&\textcolor{black}{88.51}
&\textcolor{black}{79.06}&\textcolor{black}{88.27}&\textcolor{black}{86.02}
&\textcolor{black}{82.44}&\textcolor{black}{90.48}&\textcolor{black}{86.91}\\

\midrule

1&Mean Text Reconstruction
&\textcolor{black}{80.76}&\textcolor{black}{88.73}&\textcolor{black}{84.91}
&\textcolor{black}{83.74}&\textcolor{black}{91.17}&\textcolor{black}{87.68}

&\textcolor{black}{85.19}&\textcolor{black}{92.24}&\textcolor{black}{88.21}
&\textcolor{black}{77.90}&\textcolor{black}{86.61}&\textcolor{black}{84.35}

&\textcolor{black}{81.90}&\textcolor{black}{89.69}&\textcolor{black}{86.29}\\
2&Random Text Reconstruction
&\textcolor{black}{80.58}&\textcolor{black}{88.68}&\textcolor{black}{84.87}
&\textcolor{black}{83.63}&\textcolor{black}{91.10}&\textcolor{black}{87.61}

&\textcolor{black}{85.12}&\textcolor{black}{92.21}&\textcolor{black}{88.19}
&\textcolor{black}{77.82}&\textcolor{black}{86.57}&\textcolor{black}{84.32}

&\textcolor{black}{81.79}&\textcolor{black}{89.64}&\textcolor{black}{86.25}\\
3&Zero Text Reconstruction
&\textcolor{black}{80.21}&\textcolor{black}{88.49}&\textcolor{black}{84.69}
&\textcolor{black}{82.89}&\textcolor{black}{90.62}&\textcolor{black}{87.01}
&\textcolor{black}{84.78}&\textcolor{black}{91.86}&\textcolor{black}{88.98}
&\textcolor{black}{77.14}&\textcolor{black}{85.94}&\textcolor{black}{83.88}
&\textcolor{black}{81.26}&\textcolor{black}{89.23}&\textcolor{black}{86.14}\\   \bottomrule
    \hline
\end{tabular}
}
\label{tab:DifferentTextAbl}
\end{table*}


\subsubsection{Influence of Different Text Reconstruction Strategies}

{\color{black}{To evaluate the contribution of semantic agent reconstruction, we replace the proposed attribute retrieval strategy with mean, random, and zero text representations. As shown in  the second group of Table~\ref{tab:DifferentTextAbl}, our reconstructed text achieves an average DSC of 82.44\%, outperforming mean (81.90\%), random (81.79\%), and zero text (81.26\%) representations. These results demonstrate that image-conditioned attribute retrieval provides useful semantic guidance for segmentation. Nevertheless, the relatively small performance differences indicate that segmentation primarily relies on the visual pathway, while textual information plays a complementary role. Thus, even when reconstructed attributes are imperfect, the model can maintain substantial segmentation capability through visual features, with reconstructed semantic information providing additional improvements.}}

\subsection{Long-Term Robustness Analysis}

To evaluate long-term robustness, we conduct 10 consecutive adaptation rounds without resetting. Specifically, when Domain A is the source domain, the model is continuously adapted to Domains B, C, and D for 10 rounds. The same protocol is applied to the other source domains.
As shown in Fig.\ref{fig:ablation} (d), MMPS-TTA maintains stable DSC performance with minor fluctuations, demonstrating its robustness against continuous domain shifts. {\color{black}{This stability can be attributed to freezing the pretrained source model and updating only the lightweight Domain Catalyst, thereby preserving the learned multimodal knowledge and reducing the risk of catastrophic forgetting during continual adaptation.}}



\subsection{Generalizability Analysis}
To evaluate the generalizability of our method, we conduct experiments on two datasets from different  modalities. QaTa-COV19 \cite{degerli2022osegnet} contains 9,258 chest X-ray images, while MosMedData \cite{hofmanninger2020automatic} provides 2,729 CT slices of lung infections. Each image in both datasets is paired with a textual description specifying whether both lungs are affected, the number of lesions, and their approximate locations. We use the Dice Similarity Coefficient ($\textit{DSC}$) and Intersection-over-Union ($\textit{IoU}$) to evaluate segmentation performance. For the source domain, we employ ResUNet \cite{zhang2019resunet} as the backbone of our multimodal model, and the incorporation of textual information is implemented following LanGuideMedSeg \cite{zhong2023ariadne}.
The results on the cross-modality pneumonia infection segmentation task are shown in Table \ref{tab:MosMedData}.
``No Adapt" baseline collapses to 0.99\% $\textit{DSC}$ because the source-domain model's feature space drifts severely when confronted with large appearance gaps between X-ray and CT.
Our MMPS-TTA improves the average $\textit{DSC}$ to 25.36\%, surpassing the second-best method PASS by 2.71\%, indicating that it performs relatively better across modalities.
\begin{table}[!htp]
\caption{Cross-modal TTA comparison results on QaTa-COV19 and MosMedData. }
\centering
\resizebox{0.8\linewidth}{!}
{
   \begin{tabular}{cccccccc}

\hline\toprule
   \multirow{3}{*}{\centering Methods}  &\multicolumn{2}{c}{\centering QaTa-COV19} &\multicolumn{2}{c}{\centering MosMedData} & \multicolumn{2}{c}{\multirow{2}{*}{\centering \textbf{Average}}}\\
     &\multicolumn{2}{c}{\centering $\xrightarrow{}\text{MosMedData}$} &\multicolumn{2}{c}{\centering $\xrightarrow{}\text{QaTa-COV19}$} & \\
   \cmidrule(r){2-3} \cmidrule(r){4-5} \cmidrule(r){6-7}

   & $\textit{DSC}$ & $\textit{IoU}$
   & $\textit{DSC}$ & $\textit{IoU}$
   & $\textit{DSC}$ & $\textit{IoU}$\\
    \midrule
No Adapt
&1.32&0.68
&0.66&0.33
&0.99&0.51\\
\cmidrule(r){1-7}
Tent\cite{wang2021tent}
&1.59&0.82
&0.43&0.21
&1.01&0.52\\
CoTTA\cite{wang2022continual}
&0.30&0.15
&0.65&0.33
&0.48&0.24\\
SAR\cite{niu2023SAR}
&1.57&0.81
&0.45&0.23
&1.01&0.52\\
DA\cite{zhang2023domainadaptor}
&0.06&0.05
&8.70&5.13
&4.38&2.59\\
TIPI\cite{nguyen2023tipi}
&14.54&9.05
&21.87&13.13
&18.21&11.09\\
VPTTA\cite{chen2024each}
&0.02&0.01
&0.26&0.13
&0.14&0.07\\
PASS\cite{zhang2025pass}
&11.32&7.44
&33.98&23.58
&22.65&15.15\\
GraTa\cite{chen2025gradient}
&13.33&8.27
&18.78&10.73
&16.06&9.50\\
A3-TTA\cite{wu2025a3}
&\textcolor{black}{2.18}&\textcolor{black}{1.43}
&\textcolor{black}{33.76}&\textcolor{black}{23.06}
&\textcolor{black}{17.97}&\textcolor{black}{12.25}\\
SicTTA\cite{wu2026sictta}
&\textcolor{black}{5.80}&\textcolor{black}{3.85}
&\textbf{\textcolor{black}{35.08}}&\textbf{\textcolor{black}{24.26}}
&\textcolor{black}{20.44}&\textcolor{black}{14.06}\\
MMPS-TTA
&\textbf{16.74}&\textbf{10.79}
&34.51&22.89
&\textbf{25.36}&\textbf{16.84}\\
   \bottomrule
    \hline
\end{tabular}
}
\label{tab:MosMedData}
\end{table}

\begin{figure}[!htp]
\center
  \includegraphics[width=1\linewidth]{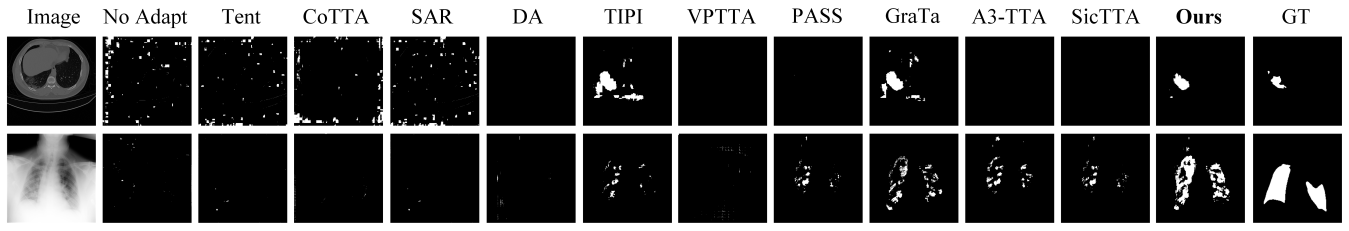}
  \caption{Qualitative comparison of cross-modality test-time adaptation methods. First row: QaTa-COV19/MosMedData; Second row: MosMedData/QaTa-COV19.}
  \label{fig:lung_pred_comp}
\end{figure}

A qualitative visual comparison is also shown in Fig. \ref{fig:lung_pred_comp}. The two-way cross-modality comparison demonstrates the effectiveness of our method. In the first row, adapting from X-ray to CT, most methods tend to misinterpret noise as the segmentation target. In the second row, adapting from CT to X-ray, the competitors fail to identify any significant regions, yielding nearly blank outputs. In contrast, our approach shows an ability to suppress noise in both cross-modality scenarios while outlining the main lesion contours, indicating its potential for generalization when faced with drastic modality shifts.

%

To further assess the generalizability of our method, we evaluate it across three datasets with different modalities and tasks: domain A (QaTa-COV19), which involves CT-based pneumonia infection segmentation; domain B (Kvasir-SEG), which focuses on RGB polyp segmentation; and domain C (ISIC2016 \cite{gutman2016skin}), an RGB skin lesion segmentation dataset containing 1,279 images.
The results are presented in Table \ref{tab:CrossModalTask}. Across three cross-modal and cross-task datasets, our MMPS-TTA achieves an average $\textit{DSC}$ of 28.37\%, outperforming all other methods.
{\color{black}{Although our method achieves relative performance improvements, the absolute segmentation accuracy remains limited in cross-modal and cross-task challenging settings.
}}

\begin{table}[!htp]
\caption{Cross-modal and cross-task TTA comparison results on  QaTa-COV19, Kvasir-SEG and ISIC2016. }
\centering
\resizebox{1\linewidth}{!}
{
   \begin{tabular}{ccccccccc}

\hline\toprule
   \multirow{2}{*}{\centering Methods}  &\multicolumn{2}{c}{\centering Domain A/Rest} &\multicolumn{2}{c}{\centering Domain B/Rest} &\multicolumn{2}{c}{\centering Domain C/Rest} & \multicolumn{2}{c}{\centering \textbf{Average}}\\
   \cmidrule(r){2-3} \cmidrule(r){4-5} \cmidrule(r){6-7} \cmidrule(r){8-9}

    & $\textit{DSC}$ & $\textit{IoU}$
    & $\textit{DSC}$ & $\textit{IoU}$
    & $\textit{DSC}$ & $\textit{IoU}$
    & $\textit{DSC}$ & $\textit{IoU}$\\
    \midrule
No Adapt
&4.87&2.53
&25.42&15.57
&15.98&9.17
&15.42&9.09\\
\cmidrule(r){1-9}
Tent\cite{wang2021tent}
&\textcolor{black}{7.93}&\textcolor{black}{4.14}
&\textcolor{black}{22.07}&\textcolor{black}{12.71}
&\textcolor{black}{20.23}&\textcolor{black}{11.51}
&\textcolor{black}{16.74}&\textcolor{black}{9.45}\\
CoTTA\cite{wang2022continual}
&1.41&0.72
&25.38&14.90
&24.36&14.42
&17.05&10.01\\
SAR\cite{niu2023SAR}
&7.94&4.15
&21.86&12.61
&22.18&12.81
&17.33&9.86\\
DA\cite{zhang2023domainadaptor}
&0.13&0.07
&25.72&15.77
&9.38&5.31
&11.75&7.05\\
TIPI\cite{nguyen2023tipi}
&11.84&6.30
&29.63&21.24
&34.36&23.35
&25.28&16.96\\
VPTTA\cite{chen2024each}
&0.00&0.00
&7.69&4.65
&0.96&0.52
&2.88&1.72\\
PASS\cite{zhang2025pass}
&\textbf{16.55}&\textbf{9.71}
&27.05&19.80
&28.41&18.87
&24.01&16.13\\
GraTa\cite{chen2025gradient}
&12.31&7.16
&29.43&20.62
&\textbf{40.70}&\textbf{28.77}
&27.48&18.85\\
A3-TTA\cite{wu2025a3}
&\textcolor{black}{0.84}&\textcolor{black}{0.50}
&\textbf{\textcolor{black}{34.86}}&\textbf{\textcolor{black}{25.34}}
&\textcolor{black}{3.37}&\textcolor{black}{1.95}
&\textcolor{black}{13.02}&\textcolor{black}{9.26}\\
SicTTA\cite{wu2026sictta}
&\textcolor{black}{7.28}&\textcolor{black}{3.94}
&\textcolor{black}{25.41}&\textcolor{black}{15.57}
&\textcolor{black}{17.19}&\textcolor{black}{10.56}
&\textcolor{black}{16.63}&\textcolor{black}{10.02}\\
MMPS-TTA
&13.55&8.18
&33.67&24.20
&37.90&27.23
&\textbf{28.37}&\textbf{19.87}\\
   \bottomrule
    \hline
\end{tabular}
}
\label{tab:CrossModalTask}
\end{table}

\section{Conclusion}
In summary, we propose MMPS-TTA for multimodal polyp segmentation that jointly addresses domain shifts and missing textual modalities.
{\color{black}{However, several limitations remain to be addressed in future work. First, the Domain Catalyst relies on source-domain BN statistics, limiting its direct extension to  models using LayerNorm. Second, Semantic Agent Reconstruction requires a manually constructed attribute vault, which may limit its scalability to diverse clinical reports. Third, MMPS-TTA lacks video-level temporal consistency evaluation, limiting its applicability to continuous endoscopic video scenarios. Fourth, despite outperforming competing methods, cross-modality and cross-task generalization remains limited.}}
\section*{References}
\bibliographystyle{IEEEtran}
\bibliography{MMPS-TTA-JBHI}

\end{document}